\pdfoutput=1
\documentclass[10pt,letterpaper]{article}

\usepackage{transfinis}

\graphicspath{{figs/}}
\usepackage{subcaption}
\usepackage{array}
\usepackage{booktabs}
\usepackage{placeins}
\usepackage{enumitem}
\usepackage{listings}
\usepackage{xspace}
\usepackage{nicefrac}

\newcommand{\model}{BoolGPT\xspace}
\newcommand{\bpac}{B-PAC\xspace}
\newcommand{\codefootnote}{%
  \begingroup
  \renewcommand{\thefootnote}{\fnsymbol{footnote}}%
  \footnote[1]{Code is available at \url{https://github.com/Transfinis-Quantum-AI/boolgpt}.}%
  \setcounter{footnote}{0}%
  \endgroup
}

\definecolor{bgteal}{HTML}{148F77}
\newcommand{\tyes}{\textcolor{bgteal!85!black}{$\checkmark$}}
\newcommand{\tno}{\textcolor{black!45}{$\times$}}

\tqtitle{Towards Pretraining and Scaling Pure Boolean Language Models}
\tqrunningtitle{Towards Pretraining and Scaling Pure Boolean Language Models}
\tqauthors{Huzi Cheng\textsuperscript{\textdagger}, Jiachen Zhao\textsuperscript{\textdagger}}
\tqaffiliation{Transfinis Quantum AI}
\tqcorrespondence{\textsuperscript{\textdagger}Correspondence: \href{mailto:hzcheng15@gmail.com}{\texttt{hzcheng15@gmail.com}}, \href{mailto:morningstarzjc@gmail.com}{\texttt{morningstarzjc@gmail.com}}}
\tqtag{Technical Report}
\tqdate{2026}

\tqabstract{%
Language models normally store real-valued weight matrices in every layer and update them by gradient descent.
Training a Boolean logic circuit instead requires choosing the input wires and truth table of each gate while earlier layers are also changing.
We ask whether next-token prediction can guide these discrete choices directly, without keeping a floating-point copy of the gate parameters.
We introduce \textbf{\model}\codefootnote, an autoregressive language model whose Transformer trunk replaces all dense linear layers with four-input Boolean gates (\texttt{LUT-4}) and runs with multiplier-free integer and bitwise operations.
During training, one backward pass propagates approximate gradients across layer activations, while each layer accumulates evidence across token chunks to rewire gates and update truth tables in place and the trunk itself contains zero trainable floating-point parameters.
Pretraining from scratch on FineWeb up to $20\text{M}$ tokens and $155\text{M}$ gates, \model scales consistently with both data and circuit size, with learned gates substantially outperforming frozen-circuit baselines, especially at larger scales.
Compared to floating-point training, \model surpasses standard \texttt{SGD} entirely and \texttt{Adam} in early stages, while cutting peak training memory by $72.5\%$ to $4.18\text{ GiB}$ at $155\text{M}$ gates.
Together, these results take a step toward pretraining and scaling pure Boolean language models directly in discrete logic, without floating-point weights.%
}

\begin{document}

\maketqtitle

\section{Introduction}
\label{sec:intro}

\begin{figure}[!t]
  \centering
  \includegraphics[width=\textwidth]{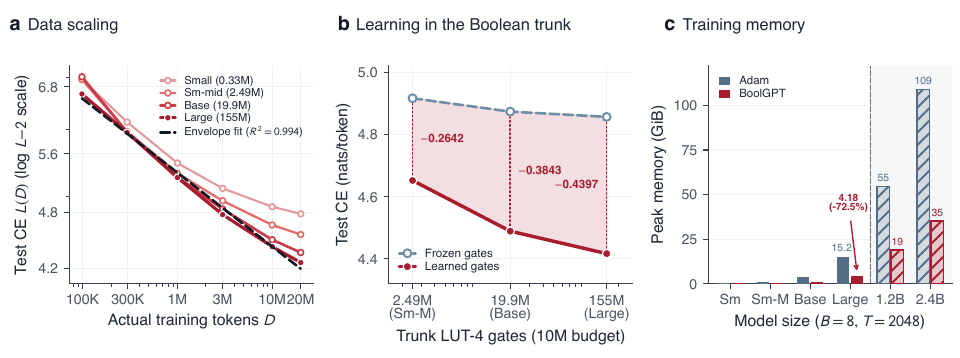}
  \caption{%
    \textbf{Scaling and learning in pure-Boolean Transformer trunks on FineWeb (\texttt{BPE-4096}).}
    \textbf{(a)} Test cross-entropy (CE, lower is better) across actual training tokens $D$ for four \model sizes ($0.33\text{M}$ to $155.19\text{M}$ \texttt{LUT-4} gates), plotted on logarithmic axes of $L(D) - E$ with fixed offset $E = 2.0\text{ nats/token}$.
    The dashed line fits the lowest test CE at each of the six budgets, all attained by \texttt{Large} ($R^2 = 0.994$).
    \textbf{(b)} Matched $10\text{M}$-token comparison between twin-initialized frozen gates (slate blue) and learned gates (carmine) from \texttt{Small-mid} through \texttt{Large} (\texttt{Small} is omitted because no matched frozen control was run); both settings train the outer embedding and linear output projection with \texttt{Adam}.
    \textbf{(c)} Peak training memory on an \texttt{RTX 5090} ($B = 8, T = 2{,}048$) for \texttt{Adam} without activation recomputation and \model with recomputation.
    Hatched bars show projections for the $1.2\text{B}$ and $2.4\text{B}$ parameter scales.%
  }
  \label{fig:scaling_overview}
\end{figure}

Can an autoregressive language model learn by changing the input wires and truth tables of Boolean logic gates?
In a standard Transformer~\citep{vaswani2017attention}, gradient descent adjusts the real-valued weights of the attention and feedforward projections.
In a discrete logic circuit, each gate instead reads a fixed number of binary wires and applies a Boolean truth table, so changing a wire index or flipping a truth-table entry is a discrete edit while upstream layers are also changing.
Moreover, if a model retains floating-point token embeddings and an output vocabulary projection at its boundaries, an apparent improvement with model width could arise solely from those outer matrices rather than from learning inside the Boolean circuit.
Testing whether discrete circuit optimization contributes to language modeling therefore requires comparing learned gates directly against a matched frozen-gate circuit whose outer vocabulary interfaces are trained under the exact same protocol (Figure~\ref{fig:scaling_overview}b).

\textbf{Related work.}
Existing low-bit, binary, and integer neural architectures differ first in what state they store during training (Table~\ref{tab:paradigms}A).
BitNet~\citep{wang2023bitnet,ma2024era} and MatMul-free language models~\citep{zhu2024scalable} use binary or ternary weights in linear projections.
BitState also makes the recurrent state discrete, with integer products between gates and state coordinates~\citep[Equations~6 and~7]{wu2026bitstate}.
These models retain real-valued latent weights during training and use straight-through estimators (STEs) to propagate gradients through quantization~\citep{bengio2013estimating,hubara2016binarized,bai2021binarybert}.
Bop~\citep{helwegen2019latent} updates binary weights directly, flipping a weight when the moving average of its gradient exceeds a threshold in magnitude and has the same sign as the weight.
BOLD~\citep{nguyen2024bold} uses Boolean variations to train networks with Boolean weights or activations, including models for image classification and semantic segmentation.
Multi-Boolean architectures~\citep{tran2026multiboolean} fine-tune pretrained language models using Boolean weight matrices and floating-point scaling factors.
Separately, integer-only Transformer inference schemes such as I-BERT~\citep{kim2021ibert} and I-ViT~\citep{li2023ivit} approximate \texttt{Softmax}, layer normalization, and nonlinearities with integer arithmetic after floating-point training, while NITI~\citep{wang2022niti} trains convolutional networks with integer weights and gradients rather than wire-addressed Boolean lookup tables.

\begin{table}[!t]
  \caption{%
    Training state, update rules, and discrete-primitive backward surrogates.
    \textbf{A} compares training state, update rules and the work per step.
    The last two columns indicate whether the entire inference trunk avoids multiplication and whether the cited work pretrains a language model from scratch.
    \textbf{B}: Complete specification of every discrete trunk operation in \model paired with its training-time activation-side backward surrogate; gate truth tables and wire indices are updated discretely without latent weights, whereas outer \texttt{wte} (\texttt{BF16}) and linear \texttt{lm\_head} (\texttt{FP32} master weights) use \texttt{Adam}.%
  }
  \label{tab:paradigms}
  \centering
  \scriptsize
  \setlength{\tabcolsep}{2.2pt}
  \renewcommand{\arraystretch}{1.18}
  \begin{tabular*}{\textwidth}{@{\extracolsep{\fill}}@{}llllll@{}}
    \toprule
    \textbf{A. Training Family} & \textbf{Trunk Training State} & \textbf{Update Guidance} & \textbf{Work/Step} & \textbf{0 Trunk Mul} & \textbf{Scratch LM} \\
    \midrule
    \texttt{FP32 / BF16} Adam GPT & Continuous weights + moments & Exact backprop & $1$ fwd + $1$ bwd & \tno & \tyes \\
    BitNet / MatMul-free & Latent weights + moments & Weight-space STE & $1$ fwd + $1$ bwd & \tno & \tyes \\
    BitState & Latent weights + moments & STE & $1$ fwd + $1$ bwd & \tno & \tyes \\
    Bop & Binary weights + EMA & Thresholded EMA & $1$ fwd + $1$ bwd & \tno & \tno \\
    Multi-Boolean & Boolean kernels + scales & Boolean fine-tuning & $1$ fwd + $1$ bwd & \tno & \tno \\
    MeZO~\citep{malladi2023fine} & Continuous weights & $1$-dir.\ SPSA & $2$ fwd & \tno & \tno\,(FT) \\
    EGGROLL (EGG) & \texttt{int8} weights & Low-rank perturbations & Batched population & \tno & \tyes \\
    Dust & Continuous weights & Activation perturbations & Cached fwd + draws & \tno & \tyes \\
    DLGN~\citep{petersen2022deep} & Gate logits & Softmax relaxation & $1$ fwd + $1$ bwd & \tyes & \tno \\
    DWN & LUT entries + mapping scores & Extended finite differences & $1$ fwd + $1$ bwd & \tyes & \tno \\
    \bpac~\citep{cheng2026bpac} & Discrete \texttt{LUT-2} + holdout stats & Exact bit-flip diff. & $1$ fwd + $1$ bwd & \tyes & \tno \\
    \textbf{\model (Ours)} & \textbf{Discrete \texttt{LUT-4} + pool} & \textbf{Act.\ surr.\ + seq.\ test} & \textbf{$1$ fwd + $1$ bwd} & \textbf{\tyes} & \textbf{\tyes} \\
    \bottomrule
  \end{tabular*}
  \vspace{4pt}
  \begin{tabular}{@{}p{0.23\textwidth}p{0.31\textwidth}p{0.43\textwidth}@{}}
    \toprule
    \textbf{B. Trunk Primitive} & \textbf{Discrete / Integer Forward Operation} & \textbf{Activation-Side Backward Surrogate ($g_y \mapsto g_x$)} \\
    \midrule
    \texttt{BooleanLinear} (\texttt{Bp6}+\texttt{LUT-4}) & $w_{c,k} = \mathbf{1}[z_c + \xi_c > \tau_k]$,\; $y_o = \frac{\alpha}{G}(2\sum_g f_{q_{o,g}}(b) - G)$ & Multilinear pin diff.\ $\Delta_j f_{o,g} \in \{-1,0,+1\}$ $\times$ local ramp $1/\Delta_\tau$ (Eq.~\eqref{eq:multilinear_dx}) \\
    \texttt{L1-Shift} normalization & $y = 2^{-k_{\mathrm{sh}}} x$,\; $k_{\mathrm{sh}} = \lfloor \log_2 \max(1, \lfloor 1.5\,\overline{|x|} \rfloor) \rfloor$ (\texttt{CLZ}) & Tangent projection $2^{-k_{\mathrm{sh}}}\bigl(g_y - \operatorname{sign}(x)\frac{\langle g_y, x \rangle / m}{\max(\overline{|x|}, \varepsilon)}\bigr)$ \\
    $4$-thresh.\ $Q/K$ + \texttt{CyclicBitRoPE} & $b_{r,m} = \operatorname{sign}(u_r - \tau_m)$,\; cyclic wire perm.\ $\pi_t(b_t)$ & Inverse perm.\ $\pi_t^{-1}$, windowed logistic $2\beta_\tau \sigma(z)(1{-}\sigma(z))\mathbf{1}[|z|{\le}6]$ ($\beta_\tau{=}3$) \\
    \texttt{Q6} value grid rounding & $v_{\mathrm{q6}} = \lfloor 64\, u \rfloor / 64$ (maps to integer $\hat{v} \in \mathbb{Z}$) & Identity pass-through $g_u = g_{v_{\mathrm{q6}}}$ ($0$ trainable parameters) \\
    \texttt{XNOR-Popcount} + \texttt{ShiftMax} & $w_{t,j} = 2^{11 - e_{t,j}}\mathbf{1}[e_{t,j}{<}12]$,\; $p_{t,j} = w_{t,j}\widehat{Z}_t^{-1}$ & $g_{v_j} = \sum_t p_{t,j} g_{y_t}$;\; $g_{s_{t,j}} = \kappa \ln 2\, p_{t,j}(\delta_{t,j} - \sum_l p_{t,l}\delta_{t,l})$, $\delta_{t,j}{=}\langle g_{y_t}, v_j\rangle$ \\
    $32$-bit \texttt{AND-MUX} highway & $y_{\mathrm{mux}} = (\hat{y} \gg 1) \,\&\, (-g)$,\; $g = \mathbf{1}[2 S_{\mathrm{gate}} \ge G_{\mathrm{gate}}]$ & Value $\frac{1}{2} g \cdot g_{\mathrm{res}}$;\; gate $\frac{1}{2} y \cdot g_{\mathrm{res}} \cdot 2\beta_g \sigma(z)(1{-}\sigma(z))\mathbf{1}[|z|{\le}6]$ ($\beta_g{=}1.5$) \\
    \bottomrule
  \end{tabular}
\end{table}

Prior approaches also differ in how the training loss guides parameter updates.
MeZO~\citep{malladi2023fine} estimates a directional derivative from two forward passes with opposite weight perturbations.
EGGROLL evaluates low-rank weight perturbations in parallel and weights each perturbation by its fitness score.
\citet{sarkar2026evolution} used this method to pretrain EGG, a recurrent language model with integer weights and activations.
Dust~\citep{dahal2026dust} perturbs activations independently at each token and estimates gradients by averaging the noise weighted by the resulting loss reductions.
For a draw that perturbs one block, Dust reuses cached activations and reruns the network from that block onward.

The original differentiable logic gate network (DLGN) learns a softmax mixture of Boolean operations at each gate~\citep{petersen2022deep}.
Subsequent work arranges gates in convolutional trees~\citep{petersen2024convolutional}, reduces the number of parameters per gate~\citep{ruttgers2026light}, or carries state across sequence positions~\citep{buhrer2025recurrent}.
Other variants make discrete choices during training.
\citet{yousefi2025mind} combine Gumbel noise with an STE, and \citet{an2026depth} use STEs for both input and operation selection.
Differentiable weightless neural networks (DWNs) instead learn lookup-table entries and input mappings, using extended finite differences to approximate derivatives with respect to binary inputs~\citep{bacellar2024dwn}.
Direct discrete learners, including Tsetlin automata~\citep{granmo2018tsetlin}, Reverse Derivative Ascent~\citep{wilson2021rda}, Practical Boolean Backpropagation~\citep{golbert2025practical}, and Boolean Propagation, Accumulation, and Consolidation~\citep[\bpac;][]{cheng2026bpac}, edit $\{0, 1\}$ circuits without continuous truth-table relaxations, with \bpac scaling two-input gate circuits to $10.24\text{M}$ slots on image classification benchmarks.
Whether direct discrete wire and truth-table optimization can train deep causal Transformers from scratch and improve systematically with token budget and gate count has not been established.

We study this question with \textbf{\model}, separating continuous activation-side credit propagation between layers from discrete gate updates inside every trunk projection.
Across layers, one backward pass computes directional sensitivities on activation interfaces by combining exact multilinear Boolean pin differences through \texttt{LUT-4} gates with local surrogate derivatives across threshold comparators and shift-normalized integer operations (Table~\ref{tab:paradigms}B).
Within each projection, $128$-token sequence chunks separate candidate proposal search from sequential studentized acceptance testing in a sparse challenger pool, overwriting wire indices and $16$-bit truth tables directly while maintaining zero trainable floating-point parameters across all $7L$ trunk projections.
Across six FineWeb budgets from $100\text{K}$ to $20\text{M}$ tokens, test cross-entropy falls with more data at every model size (Figure~\ref{fig:scaling_overview}a).
At $10\text{M}$ tokens, learning the gates reduces test cross-entropy by $0.2642$ to $0.4397\text{ nats/token}$ relative to freezing them, with the largest gain on \texttt{Large} (Figure~\ref{fig:scaling_overview}b).
In a separate memory benchmark, \texttt{Large} peaks at $4.18\text{ GiB}$ with activation recomputation (Figure~\ref{fig:scaling_overview}c).

\begin{figure}[!t]
  \centering
  \includegraphics[width=\textwidth]{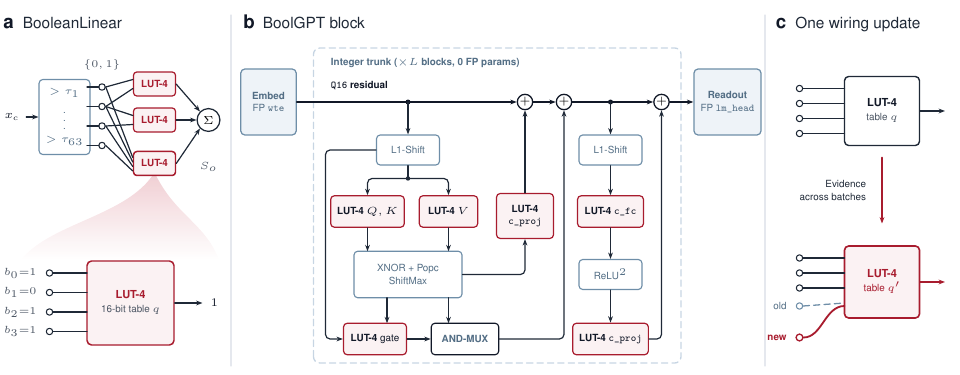}
  \caption{%
    \textbf{From a \texttt{LUT-4} gate to a pure-Boolean Transformer block.}
    \textbf{(a)} Each \texttt{BooleanLinear} output sums $G$ gate outputs from binary wires formed by comparing each input channel with $63$ thresholds.
    \textbf{(b)} The floating-point embedding and vocabulary readout flank $L$ blocks that use Boolean projections and a \texttt{Q16} residual stream at inference.
    \textbf{(c)} Evidence across batches guides the replacement of one input wire and the gate's truth table $q$ with a new wire and table $q'$.%
  }
  \label{fig:architecture}
\end{figure}

\newpage
\section{\model}
\label{sec:method}

\subsection{Architecture}
\label{sec:architecture}

A \texttt{BooleanLinear} projection maps an input vector $x \in \mathbb{R}^{C_{\mathrm{in}}}$ to $C_{\mathrm{out}}$ output channels without floating-point weights (Figure~\ref{fig:architecture}a).
Each input channel $c \in \{1, \dots, C_{\mathrm{in}}\}$ is standardized by running statistics $(\mu_c, \sigma_c)$ and compared against $63$ uniform thresholds $\tau_1 < \dots < \tau_{63}$ spanning $[-\tau_{\max}, +\tau_{\max}]$ with $\tau_{\max} = 2.40$ and spacing $\Delta_\tau = 2\tau_{\max}/62$ (or $[-1.20, +2.40]$ after non-negative \texttt{Squared-ReLU} activations), producing $63 C_{\mathrm{in}}$ binary wires in $\{0, 1\}$.
For each output channel $o \in \{1, \dots, C_{\mathrm{out}}\}$, $G$ parallel \texttt{LUT-4} gates ($G$ a power of two) each index four binary wires $p_{o,g} = (w_0, w_1, w_2, w_3)$ and evaluate a $16$-bit truth table $q_{o,g} \in \{0, \dots, 2^{16}-1\}$ via $f_{q_{o,g}}(b) = (q_{o,g} \gg \sum_{j=0}^3 2^j b_j) \,\&\, 1$.
Summing the $G$ binary gate outputs with unit weights gives the integer count $S_o(x) \in \{0, \dots, G\}$ and dyadic output
\begin{equation}
  \label{eq:readout}
  S_o(x) = \sum_{g=0}^{G-1} f_{q_{o,g}}\!\bigl(b_{o,g}(x)\bigr), \qquad
  y_o(x) = \frac{\alpha}{G}\bigl(2 S_o(x) - G\bigr),
\end{equation}
with fixed power-of-two scale $\alpha \in \{2, 4\}$.
To preserve constant wire fan-in coverage $4G/d$ as model width $d$ grows, we set $G = d$ for the six primary projections in each block ($Q, K, V$, attention \texttt{c\_proj}, \texttt{mlp.c\_fc}, and \texttt{mlp.c\_proj}) and $G_{\mathrm{gate}} = \max(128, \min(256, \lfloor d/2 \rfloor))$ for the $2d \to d$ \texttt{AND-MUX} control projection \texttt{c\_gate}, giving $L(9d^2 + G_{\mathrm{gate}} d)$ trunk \texttt{LUT-4} gates across $L$ blocks.
On residual output projections (\texttt{attn.c\_proj} and \texttt{mlp.c\_proj}), independent random truth tables inject $O(\alpha/\sqrt{G})$ variance into every block at step $0$, whereas constant-$0$ tables have zero single-pin differences.
We therefore initialize residual-projection gates in complementary twin pairs $(2r, 2r+1)$ sharing initial wires $p_{o,2r+1} = p_{o,2r}$ with balanced $8$-ones truth tables $q_{o,2r}$ and $q_{o,2r+1} = \neg q_{o,2r} \bmod 2^{16}$, so $f_{q_{o,2r}}(b) + f_{q_{o,2r+1}}(b) = 1$ for every input, $S_o(x) = G/2$, and $y_o(x) \equiv 0$ at initialization.

Figure~\ref{fig:architecture}b traces one \model block of width $d = 2^{s_d}$ and $H$ heads ($d_h = d/H = 64$) over a signed $32$-bit \texttt{Q16} integer residual stream $\hat{x}_\ell \in \mathbb{Z}^d$ ($1.0 \leftrightarrow 2^{16}$), where each block adds an entry anchor shift $\hat{x}_\ell \leftarrow \hat{x}_\ell + (\hat{x}_0 \gg 3)$.
Prior to attention, prior to the \texttt{MLP}, and per head after value aggregation, we replace \texttt{RMSNorm}~\citep{zhang2019root} with power-of-two \texttt{L1-Shift} normalization: from the $64$-bit mean absolute value $\bar{a} = (\sum_{i=1}^m |\hat{x}_i|) \gg s_m$ over width $m = 2^{s_m}$, hardware count-leading-zeros (\texttt{CLZ}) computes $k_{\mathrm{sh}} = \lfloor \log_2 \max(1, \bar{a} + (\bar{a} \gg 1)) \rfloor - 16$ and shifts $\mathrm{norm}(\hat{x})_i = \hat{x}_i \gg k_{\mathrm{sh}}$ (or $\ll -k_{\mathrm{sh}}$ when $k_{\mathrm{sh}} < 0$) without division.
In the attention branch, Boolean projections \texttt{c\_q} and \texttt{c\_k} compare each channel against four symmetric thresholds $\mathrm{round}(2^{16} \cdot (-0.6, -0.2, +0.2, +0.6))$ to emit $D_{\mathrm{bit}} = 4 d_h = 256$ binary wires per head.
After applying \texttt{CyclicBitRoPE} cyclic wire permutations across coprime sub-blocks (a bitwise analogue of \texttt{RoPE}; \citealp{su2024roformer}), packed \texttt{XNOR-Popcount} evaluates exact $L_1$ similarity $s_{\mathrm{dot}}(t, j) = 2\operatorname{Popcount}(\neg(\tilde{q}_t \oplus \tilde{k}_j)) - D_{\mathrm{bit}} \in [-256, +256]$.
Scores are shifted left by $3$, offset by dyadic \texttt{ALiBi} slopes~\citep{press2022train} $s_{t,j}^{(8)} = (s_{\mathrm{dot}}(t, j) \ll 3) - a_h(t - j)$ within causal window $W_\ell$ (repeating short, short, short, long windows of $1{,}024$ and $2{,}048$ tokens, with the final block long), and converted to $12$-level dyadic weights $w_{t,j} = \mathbf{1}[e_{t,j} < 12]\cdot 2^{11 - e_{t,j}}$ via integer base-$2$ \texttt{ShiftMax}~\citep{li2023ivit}, where $e_{t,j} = (\delta_{t,j} + (\delta_{t,j} \gg 1)) \gg r_s$ ($r_s = 7$) for row drop $\delta_{t,j} = \max_{l \le t} s_{t,l}^{(8)} - s_{t,j}^{(8)}$.
Multiplying $\sum_{j \le t} w_{t,j} \hat{v}_j$ over \texttt{Q6}-rounded values $\hat{v}_j = (\hat{x}_{\mathrm{norm},j} \gg 11) + \hat{v}_{\mathrm{bool},j}$ by a $3$-bit shift-add reciprocal $\widehat{Z}_t^{-1}$ and applying per-head \texttt{L1-Shift} produces attention output $\hat{y}_t$.
Because passing $\hat{y}_t$ solely through \texttt{attn.c\_proj} re-quantizes aggregated context vectors into $63$ comparator bins at every block, \texttt{c\_gate} maps $[\hat{x}_{\mathrm{norm},t}, \hat{y}_t]$ to a binary mask $g_{t,c} = \mathbf{1}[2 S_{\mathrm{gate},c} \ge G_{\mathrm{gate}}] \in \{0, 1\}$ that gates a $32$-bit two's-complement \texttt{AND-MUX} highway directly onto the residual stream alongside twin-initialized \texttt{attn.c\_proj}:
\begin{equation}
  \label{eq:andmux}
  \hat{x}_{\mathrm{mid},t,c} = \hat{x}_{\ell,t,c} + \bigl((\hat{y}_{t,c} \gg 1) \,\&\, (-g_{t,c})\bigr) + \hat{z}_{\mathrm{proj},t,c}(\hat{y}_t).
\end{equation}
The \texttt{MLP} branch applies \texttt{L1-Shift}, expands $d \to 4d$ via \texttt{mlp.c\_fc}, applies \texttt{Squared-ReLU}~\citep{so2021primer}, and projects $4d \to d$ via twin-initialized \texttt{mlp.c\_proj}.
The $L$-layer trunk contains $0$ trainable floating-point parameters; outside the trunk, the token embedding table \texttt{wte} ($V \times d$, stored in \texttt{BF16}) and the untied linear output projection \texttt{lm\_head} (\texttt{nn.Linear}, $d \times V$) map between discrete tokens and the entry/exit residual stream.

\subsection{Gate Learning}
\label{sec:gate_learning}

We separate inter-layer credit assignment on activations from parameter updates on wires and truth tables.
During \texttt{model.train()}, each \texttt{BooleanLinear} layer updates lagged exponential moving averages $(\mu_c, \sigma_c)$ of its input channels and applies register-level \textbf{Stochastic Rounding}~\citep{gupta2015deep} by adding counter-based uniform noise $\xi_c \sim \mathcal{U}(-\frac{1}{2}\Delta_\tau, +\frac{1}{2}\Delta_\tau)$ before threshold comparison:
\begin{equation}
  \label{eq:sr_binning}
  w_{c,k}(x) = \mathbf{1}\!\left[\frac{x_c - \mu_c}{\sigma_c} + \xi_c > \tau_k\right] \in \{0, 1\}, \qquad k = 1, \dots, 63.
\end{equation}
Taking the expectation of $w_{c,k}(x)$ over $\xi_c$ at fixed standardized input $z_c = (x_c - \mu_c)/\sigma_c$ yields a local windowed surrogate derivative of constant slope $\phi_k(z_c) = 1/\Delta_\tau$ inside $[\tau_k - \frac{1}{2}\Delta_\tau, \tau_k + \frac{1}{2}\Delta_\tau]$ and $0$ outside.
Through each \texttt{LUT-4} gate $(o, g)$, holding the realized binary values $b_{-j}$ on the other three pins fixed defines the exact multilinear Boolean difference $\Delta_j f_{o,g}(b) = f_{q_{o,g}}(b_j{=}1, b_{-j}) - f_{q_{o,g}}(b_j{=}0, b_{-j}) \in \{-1, 0, +1\}$.
Combining $\Delta_j f_{o,g}(b)$ with upstream sensitivity $g_o = \partial \mathcal{L} / \partial y_o$ and the active threshold window $\phi_{k(w_j)}(z_c)$ yields the single-pass activation surrogate
\begin{equation}
  \label{eq:multilinear_dx}
  \frac{\widetilde{\partial}\mathcal{L}}{\partial x_c} = \frac{1}{\sigma_c} \sum_{o=1}^{C_{\mathrm{out}}} g_o \frac{2\alpha}{G} \sum_{g=0}^{G-1} \sum_{j : c(w_j)=c} \Delta_j f_{o,g}(b)\, \phi_{k(w_j)}(z_c),
\end{equation}
paired across the rest of the block with the activation surrogates in Table~\ref{tab:paradigms}B (including the identity gradient across \texttt{Q6} value rounding).
Equation~\eqref{eq:multilinear_dx} applies strictly to activation signals between layers: as shown for path sample-analytic estimators in stochastic binary networks~\citep{shekhovtsov2020path}, multiplying realized downstream pin differences by local threshold slopes forms a biased single-pass surrogate when upstream wires reconverge across nonlinear gates, trading reconvergence bias for $O(1)$-pass evaluation without storing per-gate intermediate activations.
At step $0$, twin pairs cancel in Equation~\eqref{eq:multilinear_dx} because $\Delta_j f_{2r}(b) + \Delta_j(\neg f_{2r})(b) = 0$, yet every block's residual output channels receive nonzero $g_o$ directly from \texttt{lm\_head} along the additive residual path, allowing early gate commits to break twin symmetry and open cross-layer credit flow on subsequent steps.

Each projection splits the batch into $128$ chunks of $128$ consecutive tokens and uses one quarter of the chunks to propose gate edits (Figure~\ref{fig:architecture}c).
The search scores changes to truth tables, thresholds and input wires using a lower confidence bound on the estimated gain.
On the remaining chunks, we compare each candidate with the current gate and accumulate evidence across batches using a studentized statistic inspired by sequential testing~\citep{wald1945sequential}.
Each channel accepts a limited number of the highest-ranked candidates that meet the sample and score thresholds, with at most one edit per gate per step.

\subsection{Integer Inference}
\label{sec:integer_inference}

At evaluation and integer export, Stochastic Rounding is disabled ($\xi_c \equiv 0$).
Each channel's running statistics $(\mu_c, \sigma_c)$ and thresholds $\tau_k$ fold offline into $63$ monotone signed \texttt{int32} thresholds $K_{c,k}$ on the \texttt{Q16} bus, and in \texttt{mlp.c\_proj} the monotone square root of \texttt{Squared-ReLU} over centered non-negative gate excess $u = \max(0, 2 S_{\mathrm{fc}} - G) \in \{0, 2, \dots, G\}$ folds directly into integer comparator thresholds $k_{\sqrt{\cdot}}[c, k]$, executing $\mathbf{1}[u_c \ge k_{\sqrt{\cdot}}[c, k]]$ without multiplications.
Because $G$ and $\alpha$ are powers of two, every \texttt{BooleanLinear} readout maps onto \texttt{Q16} by an exact bit shift $(2 S_o - G) \ll (16 + \log_2 \alpha - \log_2 G)$, and computing leading-bit exponents via hardware $31 - \texttt{\_\_clz}$ eliminates floating-point $\log_2$ rounding ambiguity at exact powers of two.

For each selected \model checkpoint, we compare the \texttt{CUDA} trunk with an integer reference implementation on the first $256$ positions of two validation sequences.

\section{Pretraining and Scaling}
\label{sec:scaling}

\subsection{Setup}
\label{sec:setup}

We pretrain all models from scratch on FineWeb~\citep[\texttt{sample-10BT};][]{penedo2024fineweb} using the $4{,}096$-token \texttt{BPE} tokenizer and data split of \citet{dahal2026dust}: skipping the $200{,}000$ tokenizer-training documents, we draw nested training pools for six nominal token budgets ($100\text{K}$, $300\text{K}$, $1\text{M}$, $3\text{M}$, $10\text{M}$, and $20\text{M}$ tokens, corresponding to $6$, $18$, $61$, $183$, $610$, and $1{,}220$ steps at batch size $B = 8$ and sequence length $T = 2{,}048$, or $16{,}384$ tokens/step) alongside locked validation and test sets of $544 \times 2{,}048 = 1{,}114{,}112$ tokens each ($3.3404$ UTF-8 bytes/token on test, giving bits per byte $\text{BPB} = 0.43189 \times \text{CE}$).
Every token budget is executed as a separate training run with its own final-$20\%$ linear warmdown schedule to $0.10\times$ base rate, and we report test cross-entropy (\texttt{nats/token}) at the checkpoint with lowest validation cross-entropy.

We evaluate four model sizes with $d_h = 64$: \texttt{Small} ($L{=}2, d{=}128, H{=}2$; $327{,}680$ \texttt{LUT-4} gates vs.\ $0.39\text{M}$ floating-point trunk parameters and $1.05\text{M}$ outer vocabulary parameters), \texttt{Small-mid} ($L{=}4, d{=}256, H{=}4$; $2{,}490{,}368$ gates vs.\ $3.15\text{M}$ trunk and $2.10\text{M}$ vocabulary parameters), \texttt{Base} ($L{=}8, d{=}512, H{=}8$; $19{,}922{,}944$ gates vs.\ $25.17\text{M}$ trunk and $4.19\text{M}$ vocabulary parameters), and \texttt{Large} ($L{=}16, d{=}1{,}024, H{=}16$; $155{,}189{,}248$ gates vs.\ $201.33\text{M}$ trunk and $8.39\text{M}$ vocabulary parameters).
Across both Boolean and floating-point families, the outer \texttt{wte} and \texttt{lm\_head} matrices share the exact same \texttt{Adam} optimizer~\citep{kingma2015adam} ($\beta_1 = 0.8, \beta_2 = 0.95, \varepsilon = 10^{-8}$) with width-scaled learning rates $\eta_{\mathrm{wte}} = 0.20$ and $\eta_{\mathrm{head}} = 0.002\,(512/d)^{0.75}$.
Inside the $L$-layer trunk, we compare \textbf{\model ($G = d$)} against twin-initialized \textbf{Frozen-Trunk} controls at $10\text{M}$ tokens ($0$ gate updates) and matched floating-point Pre-LN Transformer trunks (\texttt{RMSNorm}, \texttt{RoPE}, \texttt{Softmax} attention, \texttt{Squared-ReLU} \texttt{MLP}, \texttt{BF16} mixed precision with FlashAttention~\citep{dao2022flashattention}) trained with zero-momentum \textbf{\texttt{FP32 SGD0}} ($\eta_{\mathrm{trk}} = 0.50\,(512/d)^{0.5}$), momentum-$0.9$ \textbf{\texttt{FP32 SGDM}} ($\eta_{\mathrm{trk}} = 0.50\,(512/d)^{0.5}$, run at $10\text{M}$ and $20\text{M}$), and \textbf{\texttt{FP32 Adam}} ($\eta_{\mathrm{trk}} = 0.002\,(512/d)^{0.75}$).
Figure~\ref{fig:ablations}b shows the learning-rate sweeps for both \texttt{SGD} baselines.
Every \model run and every frozen-gate control in Table~\ref{tab:scaling_grid} passed the sampled $2 \times 256$-token integer trunk check with $0.0$ maximum discrepancy.

\begin{table}[!t]
  \caption{%
    Pretraining test cross-entropy in nats/token (lower is better; $\text{BPB} = 0.43189 \times \text{CE}$ shown in parentheses at $10\text{M}$ and $20\text{M}$) on FineWeb \texttt{BPE-4096} ($0$ trainable floating-point trunk parameters in \model).
    Every \model and \texttt{Frozen-Trunk} checkpoint passed the sampled $2 \times 256$-token \texttt{CUDA}-versus-integer reference trunk check ($\text{max\_err} = 0.0$).
    Panel A covers four model sizes and six token budgets, with dashes for untested settings.
    Panel B summarizes \texttt{Small-mid} at $10\text{M}$ tokens and \texttt{Base} at $20\text{M}$ tokens.%
  }
  \label{tab:scaling_grid}
  \centering
  \scriptsize
  \setlength{\tabcolsep}{2.0pt}
  \renewcommand{\arraystretch}{1.16}
  \resizebox{\textwidth}{!}{%
  \begin{tabular}{@{}llrrrrrrr@{}}
    \toprule
    \textbf{Method} & \textbf{Size ($L / d$)} & \textbf{Trunk Gates / Params} & \textbf{100K} & \textbf{300K} & \textbf{1M} & \textbf{3M} & \textbf{10M (BPB)} & \textbf{20M (BPB)} \\
    \midrule
    \multicolumn{9}{@{}l}{\emph{A. Scaling grid (actual tokens $= \text{steps} \times 16{,}384$)}} \\
    \model ($G = d$) & \texttt{Small} ($2 / 128$) & $0.33\text{M}$ gates & $6.9594$ & $6.1258$ & $5.4609$ & $5.1042$ & $4.8687$ ($2.103$) & $4.7824$ ($2.066$) \\
    \model ($G = d$) & \texttt{Small-mid} ($4 / 256$) & $2.49\text{M}$ gates & $6.9556$ & $5.9609$ & $5.3123$ & $4.9431$ & $4.6522$ ($2.009$) & $4.5462$ ($1.964$) \\
    \model ($G = d$) & \texttt{Base} ($8 / 512$) & $19.92\text{M}$ gates & $7.0133$ & $5.9493$ & $5.2590$ & $4.8404$ & $4.4892$ ($1.939$) & $4.3565$ ($1.882$) \\
    \model ($G = d$) & \texttt{Large} ($16 / 1{,}024$) & $155.19\text{M}$ gates & $\mathbf{6.6563}$ & $\mathbf{5.9463}$ & $\mathbf{5.2514}$ & $\mathbf{4.7731}$ & $4.4170$ ($1.908$) & $4.2570$ ($1.839$) \\
    \midrule
    Frozen-Trunk ($0$ edits) & \texttt{Small-mid} ($4 / 256$) & $2.49\text{M}$ frozen gates & - & - & - & - & $4.9164$ ($2.123$) & - \\
    Frozen-Trunk ($0$ edits) & \texttt{Base} ($8 / 512$) & $19.92\text{M}$ frozen gates & - & - & - & - & $4.8735$ ($2.105$) & - \\
    Frozen-Trunk ($0$ edits) & \texttt{Large} ($16 / 1{,}024$) & $155.19\text{M}$ frozen gates & - & - & - & - & $4.8567$ ($2.098$) & - \\
    \midrule
    \texttt{FP32 SGD0} ($\eta{=}0.50$) & \texttt{Small} ($2 / 128$) & $0.39\text{M}$ FP params & $7.0391$ & $6.2495$ & $5.5471$ & $5.2129$ & $4.9675$ ($2.145$) & $4.7363$ ($2.046$) \\
    \texttt{FP32 SGD0} ($\eta{=}0.50$) & \texttt{Small-mid} ($4 / 256$) & $3.15\text{M}$ FP params & $6.9992$ & $6.2091$ & $5.4835$ & $5.1653$ & $4.9406$ ($2.134$) & $4.7057$ ($2.032$) \\
    \texttt{FP32 SGD0} ($\eta{=}0.50$) & \texttt{Base} ($8 / 512$) & $25.17\text{M}$ FP params & $6.9325$ & $6.1781$ & $5.4277$ & $5.1290$ & $4.9152$ ($2.123$) & $4.6561$ ($2.011$) \\
    \texttt{FP32 SGD0} ($\eta{=}0.50$) & \texttt{Large} ($16 / 1{,}024$) & $201.33\text{M}$ FP params & $6.9129$ & $6.1226$ & $5.3917$ & $5.1082$ & $4.9017$ ($2.117$) & $4.7125$ ($2.035$) \\
    \midrule
    \texttt{FP32 SGDM} ($\mu{=}0.9$) & \texttt{Small} ($2 / 128$) & $0.39\text{M}$ FP params & - & - & - & - & $4.7473$ ($2.050$) & $4.4599$ ($1.926$) \\
    \texttt{FP32 SGDM} ($\mu{=}0.9$) & \texttt{Small-mid} ($4 / 256$) & $3.15\text{M}$ FP params & - & - & - & - & $4.6685$ ($2.016$) & $4.3080$ ($1.861$) \\
    \texttt{FP32 SGDM} ($\mu{=}0.9$) & \texttt{Base} ($8 / 512$) & $25.17\text{M}$ FP params & - & - & - & - & $4.6659$ ($2.015$) & $4.2618$ ($1.841$) \\
    \texttt{FP32 SGDM} ($\mu{=}0.9$) & \texttt{Large} ($16 / 1{,}024$) & $201.33\text{M}$ FP params & - & - & - & - & $4.6945$ ($2.028$) & $4.2182$ ($1.822$) \\
    \midrule
    \texttt{FP32 Adam} & \texttt{Small} ($2 / 128$) & $0.39\text{M}$ FP params & $7.1251$ & $6.4591$ & $5.6362$ & $5.1125$ & $4.6147$ ($1.993$) & $4.4183$ ($1.908$) \\
    \texttt{FP32 Adam} & \texttt{Small-mid} ($4 / 256$) & $3.15\text{M}$ FP params & $7.1170$ & $6.5481$ & $5.7846$ & $5.0034$ & $4.3954$ ($1.898$) & $4.1616$ ($1.797$) \\
    \texttt{FP32 Adam} & \texttt{Base} ($8 / 512$) & $25.17\text{M}$ FP params & $7.1185$ & $6.7639$ & $5.9947$ & $5.0433$ & $4.3155$ ($1.864$) & $4.0116$ ($1.733$) \\
    \texttt{FP32 Adam} & \texttt{Large} ($16 / 1{,}024$) & $201.33\text{M}$ FP params & $7.1323$ & $6.9747$ & $6.0923$ & $5.2937$ & $\mathbf{4.3102}$ ($\mathbf{1.862}$) & $\mathbf{3.9443}$ ($\mathbf{1.704}$) \\
    \midrule
    \multicolumn{9}{@{}l}{\emph{B. Mean $\pm$ sample SD across three seeds}} \\
    \multicolumn{3}{@{}l}{\texttt{Small-mid} @ $10\text{M}$: \model $4.6515 \pm 0.0016$ ($2.009\text{ BPB}$)} & \multicolumn{3}{l}{\texttt{FP32 SGD0}: $4.9434 \pm 0.0028$} & \multicolumn{3}{l}{\texttt{FP32 Adam}: $4.3986 \pm 0.0040$} \\
    \multicolumn{3}{@{}l}{\texttt{Base} @ $20\text{M}$: \model $4.3575 \pm 0.0056$ ($1.882\text{ BPB}$)} & \multicolumn{2}{l}{\texttt{SGD0}: $4.6744 \pm 0.0159$} & \multicolumn{2}{l}{\texttt{SGDM}: $4.2442 \pm 0.0154$} & \multicolumn{2}{l}{\texttt{Adam}: $4.0023 \pm 0.0110$} \\
    \bottomrule
  \end{tabular}%
  }
\end{table}

\subsection{Scaling Trends}
\label{sec:scaling_trends}

Figure~\ref{fig:scaling_overview}a and Table~\ref{tab:scaling_grid}A track test cross-entropy as training tokens and circuit size increase.
Along the data axis, test loss decreases across every adjacent token-budget pair for every model size ($20$ of $20$ adjacent steps).
Along the circuit-size axis, enlarging the circuit lowers test loss across every adjacent size pair from $300\text{K}$ through $20\text{M}$ tokens, whereas at the $6$-step $100\text{K}$ budget \texttt{Base} ($7.0133$) trails both \texttt{Small} ($6.9594$) and \texttt{Small-mid} ($6.9556$) while \texttt{Large} reaches $6.6563$.
Larger Boolean circuits also extract larger loss reductions from additional training tokens over the evaluated range: increasing the budget from $1\text{M}$ to $10\text{M}$ tokens lowers test CE by $0.5922$, $0.6601$, $0.7698$, and $0.8344\text{ nats/token}$ for \texttt{Small}, \texttt{Small-mid}, \texttt{Base}, and \texttt{Large}, respectively, and doubling from $10\text{M}$ to $20\text{M}$ tokens lowers test CE by $0.0863$, $0.1060$, $0.1327$, and $0.1600\text{ nats/token}$ across the same four presets (reaching $4.2570\text{ nats/token}$, or $1.839\text{ BPB}$, on \texttt{Large}).
For the dashed line in Figure~\ref{fig:scaling_overview}a, we fit $\log(L_{\min}(D)-2.0)$ against $\log D$ by ordinary least squares, where $D$ is the actual token count and $L_{\min}(D)$ is the lowest test CE at that budget.
The fitted slope is $-0.1378$ ($R^2 = 0.9941$).

Figure~\ref{fig:scaling_overview}b tests whether this capacity scaling stems from the outer floating-point vocabulary interfaces or from discrete updates inside the Boolean trunk.
At $10\text{M}$ tokens, when all \texttt{LUT-4} gates are frozen at their twin-complementary initialization and only \texttt{wte} and \texttt{lm\_head} are trained with \texttt{Adam}, expanding the model from \texttt{Small-mid} to \texttt{Large} reduces test CE by $0.0597\text{ nats/token}$ ($4.9164 \to 4.8567$).
Allowing discrete gate updates under the same outer schedule reduces test CE across the same size range by $0.2352\text{ nats/token}$ ($4.6522 \to 4.4170$).
Because depth, width, and vocabulary parameter count change together across presets, the cleanest comparison is between frozen and learned trunks at each matched preset: discrete gate learning lowers test CE by $0.2642\text{ nats/token}$ on \texttt{Small-mid}, $0.3843$ on \texttt{Base}, and $0.4397$ on \texttt{Large} (a $35.6\%$ perplexity reduction at \texttt{Large}).
At $10\text{M}$ and $20\text{M}$ tokens, \model \texttt{Base} ($4.4892$, $4.3565$) and \texttt{Large} ($4.4170$, $4.2570$) also surpass a corpus-matched smoothed $3$-gram count model ($4.6230$ and $4.4956$), indicating that the learned Boolean attention and \texttt{MLP} circuits capture longer-range context beyond local $n$-gram statistics.

\begin{figure}[!t]
  \centering
  \includegraphics[width=\textwidth]{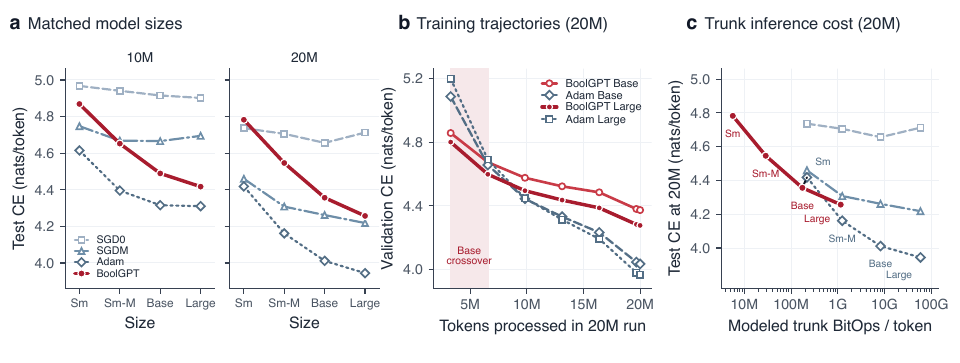}
  \caption{%
    \textbf{Comparison with floating-point trunks and modeled trunk inference cost.}
    \textbf{(a)} Aligned $10\text{M}$- and $20\text{M}$-token test CE across matched trunk dimensions comparing \model against floating-point Pre-LN trunks trained with \texttt{SGD0} (no momentum), \texttt{SGDM} (momentum $0.9$), and \texttt{Adam}.
    \textbf{(b)} Validation CE during $20\text{M}$-token training for \texttt{Base} and \texttt{Large}.
    Shading marks the interval between steps $200$ and $400$ when \texttt{Adam} overtakes \model on \texttt{Base}.
    On \texttt{Large}, the crossover occurs between steps $400$ and $600$.
    \textbf{(c)} Test CE at $20\text{M}$ tokens versus modeled inference cost per token for the trunk alone, assuming $6\text{ BitOps}$ per \texttt{LUT-4} gate and $256$ per \texttt{BF16} multiply-accumulate.
    The dashed segment marks the cross-size pair \model \texttt{Base} ($174.38\text{M BitOps/token}$, $4.3565$) versus \texttt{Adam Small} ($218.19\text{M}$, $4.4183$).%
  }
  \label{fig:baselines_cost}
\end{figure}

\subsection{Floating-Point Baselines}
\label{sec:fp_baselines}

Figure~\ref{fig:baselines_cost} and Table~\ref{tab:scaling_grid} compare \model against continuous floating-point trunks sharing identical depth, width, and outer \texttt{Adam} vocabulary interfaces.
\model has lower test CE than \texttt{SGD0} in $22$ of $24$ settings (Table~\ref{tab:scaling_grid}A).
The exceptions are \texttt{Base} at $100\text{K}$ tokens ($7.0133$ vs.\ $6.9325$) and \texttt{Small} at $20\text{M}$ ($4.7824$ vs.\ $4.7363$).
On \texttt{Large}, \model leads by $0.4847$ and $0.4555\text{ nats/token}$ at $10\text{M}$ and $20\text{M}$ tokens, respectively.
On \texttt{Base} at $20\text{M}$, the mean advantage is $0.3169\text{ nats/token}$ (Table~\ref{tab:scaling_grid}B).
At $10\text{M}$ tokens, \model leads \texttt{SGDM} at three of four sizes, trailing on \texttt{Small} ($4.8687$ vs.\ $4.7473$) and leading by $0.2775\text{ nats/token}$ on \texttt{Large} ($4.4170$ vs.\ $4.6945$).

Relative to \texttt{FP32 Adam}, the ordering reverses with training horizon.
From $100\text{K}$ through $3\text{M}$ tokens, \model leads \texttt{Adam} in all $16$ comparisons (by $0.5206\text{ nats/token}$ on \texttt{Large} at $3\text{M}$, $4.7731$ vs.\ $5.2937$).
At $10\text{M}$ and $20\text{M}$ tokens \texttt{Adam} leads at all four sizes, and at $20\text{M}$ tokens \texttt{SGDM} also leads at all four sizes (though the \texttt{SGDM} margin shrinks monotonically with circuit size from $0.3225$ on \texttt{Small} to $0.0388\text{ nats/token}$ on \texttt{Large}, $4.2182$ vs.\ $4.2570$; Table~\ref{tab:scaling_grid}B confirms $4.3575 \pm 0.0056$ for \model vs.\ $4.2442 \pm 0.0154$ for \texttt{SGDM} and $4.0023 \pm 0.0110$ for \texttt{Adam} on \texttt{Base} at $20\text{M}$).
At $10\text{M}$ tokens, the gap between \model and \texttt{Adam} narrows across the three larger presets from $0.2568\text{ nats/token}$ on \texttt{Small-mid} to $0.1737$ on \texttt{Base} and $0.1068$ on \texttt{Large} (and from $0.3846$ on \texttt{Small-mid} to $0.3449$ on \texttt{Base} and $0.3127$ on \texttt{Large} at $20\text{M}$).
During $20\text{M}$-token training (Figure~\ref{fig:baselines_cost}b), \texttt{Adam} overtakes \model in validation CE on \texttt{Base} between steps $200$ and $400$ ($3.28\text{M}$ to $6.55\text{M}$ tokens).
On \texttt{Large}, \model leads at step $400$ ($4.5982$ vs.\ $4.6909$), but \texttt{Adam} leads at step $600$ ($4.4471$ vs.\ $4.4951$ at $9.83\text{M}$ tokens).

Figure~\ref{fig:baselines_cost}c compares modeled inference costs for the trunk alone, excluding the vocabulary projection.
Under these assumptions, floating-point trunks cost $38$ to $51$ times as many \texttt{BitOps/token} as \model at matched sizes.
At $20\text{M}$ tokens, \model \texttt{Base} uses $20.1\%$ fewer modeled trunk \texttt{BitOps/token} than \texttt{Adam Small} and achieves $0.0618\text{ nats/token}$ lower test CE.

\begin{table}[!t]
  \caption{%
    Peak allocated training memory for \texttt{Adam} without activation recomputation and \model with packed wires and activation recomputation ($B = 8$, $T = 2{,}048$).
    The first four rows are \texttt{RTX 5090} measurements and the last two are projections.%
  }
  \label{tab:memory}
  \centering
  \scriptsize
  \setlength{\tabcolsep}{4.5pt}
  \renewcommand{\arraystretch}{1.18}
  \begin{tabular*}{\textwidth}{@{\extracolsep{\fill}}@{}lrrrrr@{}}
    \toprule
    \textbf{Size ($L / d$)} & \textbf{\model Trunk Gates} & \textbf{Matched FP Trunk} & \textbf{Adam Peak Memory} & \textbf{\model Peak Memory} & \textbf{Memory Change} \\
    \midrule
    \multicolumn{6}{@{}l}{\emph{Measured on RTX 5090 ($B = 8, T = 2{,}048$)}} \\
    \texttt{Small} ($2 / 128$) & $0.33\text{M}$ & $0.39\text{M}$ & $352.3\text{ MiB}$ ($0.34\text{ GiB}$) & $\mathbf{221.1\text{ MiB}}$ ($\mathbf{0.22\text{ GiB}}$) & $-37.2\%$ \\
    \texttt{Small-mid} ($4 / 256$) & $2.49\text{M}$ & $3.15\text{M}$ & $1{,}028.5\text{ MiB}$ ($1.00\text{ GiB}$) & $\mathbf{441.8\text{ MiB}}$ ($\mathbf{0.43\text{ GiB}}$) & $-57.0\%$ \\
    \texttt{Base} ($8 / 512$) & $19.92\text{M}$ & $25.17\text{M}$ & $3{,}750.0\text{ MiB}$ ($3.66\text{ GiB}$) & $\mathbf{1{,}183.3\text{ MiB}}$ ($\mathbf{1.16\text{ GiB}}$) & $-68.4\%$ \\
    \texttt{Large} ($16 / 1{,}024$) & $155.19\text{M}$ & $201.33\text{M}$ & $15{,}583.1\text{ MiB}$ ($15.22\text{ GiB}$) & $\mathbf{4{,}284.3\text{ MiB}}$ ($\mathbf{4.18\text{ GiB}}$) & $\mathbf{-72.5\%}$ \\
    \midrule
    \multicolumn{6}{@{}l}{\emph{Analytical Scale Projections ($d = 2{,}048$, $B = 8, T = 2{,}048$)}} \\
    \texttt{1.2B} ($24 / 2{,}048$) & $918.55\text{M}$ & $1.21\text{B}$ & $54.55\text{ GiB}$ & $\mathbf{18.92\text{ GiB}}$ & $-65.3\%$ \\
    \texttt{2.4B} ($48 / 2{,}048$) & $1{,}837.11\text{M}$ & $2.42\text{B}$ & $108.91\text{ GiB}$ & $\mathbf{35.10\text{ GiB}}$ & $-67.8\%$ \\
    \bottomrule
  \end{tabular*}
\end{table}

\subsection{Training Memory}
\label{sec:memory}

Figure~\ref{fig:scaling_overview}c and Table~\ref{tab:memory} report a separate training benchmark on an \texttt{RTX 5090}.
\model recomputes block activations and evaluates attention in groups of two sequences, while the \texttt{Adam} baseline stores activations for the backward pass.
Across the four measured presets, \model lowers peak training memory relative to \texttt{Adam} by $37.2\%$ on \texttt{Small} ($0.22$ vs.\ $0.34\text{ GiB}$), $57.0\%$ on \texttt{Small-mid} ($0.43$ vs.\ $1.00\text{ GiB}$), $68.4\%$ on \texttt{Base} ($1.16$ vs.\ $3.66\text{ GiB}$), and $72.5\%$ on \texttt{Large} ($4.18$ vs.\ $15.22\text{ GiB}$).
Extrapolating the measured resident state and workspace scaling to wider $d = 2{,}048$ trunks projects $18.92\text{ GiB}$ versus $54.55\text{ GiB}$ at the $1.2\text{B}$-parameter scale ($918.55\text{M}$ \texttt{LUT-4} gates) and $35.10\text{ GiB}$ versus $108.91\text{ GiB}$ at the $2.4\text{B}$-parameter scale ($1.84\text{B}$ gates).

\section{Circuit Analysis}
\label{sec:analysis}

\begin{figure}[!t]
  \centering
  \includegraphics[width=\textwidth]{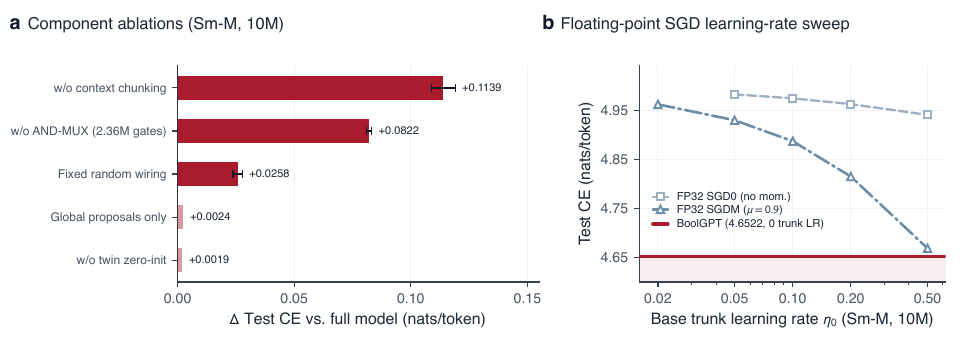}
  \caption{%
    \textbf{Component ablations and floating-point \texttt{SGD} learning-rate sweep on \texttt{Small-mid} at $10\text{M}$ tokens.}
    \textbf{(a)} Change in test CE relative to the full model ($2.49\text{M}$ gates).
    Dark bars show the mean paired difference across three seeds, with error bars indicating one sample standard deviation.
    Disabling \texttt{AND-MUX} removes $131{,}072$ \texttt{c\_gate} gates, leaving $2.36\text{M}$ active gates.
    \textbf{(b)} Test CE for \texttt{FP32 SGD0} and momentum-$0.9$ \texttt{FP32 SGDM} across base trunk learning rates scaled by $(512/d)^{0.5}$.
    The horizontal line marks \model at $4.6522$ nats/token.%
  }
  \label{fig:ablations}
\end{figure}

\subsection{Ablations}
\label{sec:ablations}

Figure~\ref{fig:ablations}a compares each ablation with its matched \texttt{Small-mid} baseline at $10\text{M}$ tokens.
Replacing $128$-token chunks with individual tokens produces the largest increase in test CE ($+0.1139 \pm 0.0051\text{ nats/token}$).
Disabling the $32$-bit \texttt{AND-MUX} context value highway increases test CE by $+0.0822 \pm 0.0011\text{ nats/token}$ ($4.7337 \pm 0.0006$); turning off \texttt{AND-MUX} also disconnects the \texttt{c\_gate} projections, reducing active trunk gates by $131{,}072$ (from $2{,}490{,}368$ to $2{,}359{,}296$).
Freezing the random initial wire connections while continuing to learn all $16$-bit \texttt{LUT-4} truth tables degrades test CE by $+0.0258 \pm 0.0020\text{ nats/token}$ ($4.6773 \pm 0.0005$), confirming that adaptive rewiring contributes beyond truth-table optimization on fixed random connectivity.
Restricting the search to global $4$-wire proposals raises test CE by $0.0024$ and removing twin initialization raises it by $0.0019$.

In Figure~\ref{fig:ablations}b, increasing the base trunk learning rate lowers test CE over the ranges tested for \texttt{SGD0} ($0.05$ to $0.50$) and \texttt{SGDM} ($0.02$ to $0.50$).
At $\eta_0 = 0.50$, their best scores are $4.9406$ and $4.6685$ nats/token, respectively, compared with $4.6522$ for \model.

\begin{figure}[!t]
  \centering
  \includegraphics[width=\textwidth]{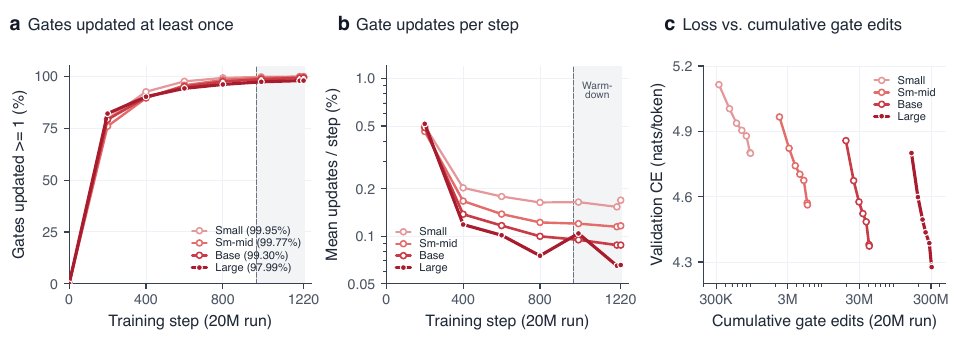}
  \caption{%
    \textbf{Gate-update dynamics across the $20\text{M}$-token training runs.}
    \textbf{(a)} Cumulative percentage of trunk \texttt{LUT-4} gates modified at least once across recorded checkpoints from \texttt{Small} through \texttt{Large}.
    \textbf{(b)} Mean percentage of gates modified per step over each recorded interval on a logarithmic vertical axis, sharing the step axis with panel \textbf{(a)}; gray shading marks the scheduled final-$20\%$ linear warmdown (steps $976$ to $1{,}220$).
    \textbf{(c)} Validation CE as a function of cumulative committed gate edits across the four circuit sizes ($0.91\text{M}$ to $306.65\text{M}$ total edits).%
  }
  \label{fig:dynamics}
\end{figure}

\subsection{Gate Dynamics}
\label{sec:dynamics}

Figures~\ref{fig:dynamics}a and~\ref{fig:dynamics}b track how the discrete netlist evolves across the $1{,}220$ steps of the $20\text{M}$-token runs.
By the end of training, $99.95\%$ (\texttt{Small}), $99.77\%$ (\texttt{Small-mid}), $99.30\%$ (\texttt{Base}), and $97.99\%$ (\texttt{Large}) of all allocated \texttt{LUT-4} gates have been updated at least once, showing that sequential recruitment reaches nearly the entire circuit across all four scales rather than cycling on a narrow subset of gates.
Over the same trajectory, the mean fraction of gates modified per step declines on a logarithmic scale from $0.46\%\text{--}0.52\%$ per step over the first $200$ steps to $0.088\%$ (\texttt{Base}) and $0.066\%$ (\texttt{Large}) per step over the final interval.
Part of the late-stage decline after step $976$ reflects the scheduled warmdown, which reduces the per-channel step flip cap alongside the outer learning rate, although the update rate already drops more than fourfold between steps $200$ and $800$ under a constant schedule multiplier.

Figure~\ref{fig:dynamics}c plots validation cross-entropy directly against the cumulative number of committed gate edits over the $20\text{M}$-token runs.
Across $1{,}220$ steps, \model commits $0.91\text{M}$ discrete gate edits on \texttt{Small}, $5.66\text{M}$ on \texttt{Small-mid}, $41.27\text{M}$ on \texttt{Base}, and $306.65\text{M}$ on \texttt{Large}, corresponding to an average of only $2.76$, $2.27$, $2.07$, and $1.98$ edits per allocated gate over the entire pretraining run.
Within every circuit size, validation cross-entropy decreases monotonically across all seven recorded edit checkpoints ($4.8006 \to 4.2769$ on \texttt{Large}), while expanding the circuit shifts the entire edit-versus-loss trajectory downward across three orders of magnitude in total committed edits.

\section{Discussion}
\label{sec:discussion}

Our results show that discrete next-token optimization can directly wire and scale multi-layer Boolean trunks, while also pointing to three open questions for scaling further.

First, although the matched frozen-gate comparison in Figure~\ref{fig:scaling_overview}b separates trunk learning from outer vocabulary adaptation, it does not yet isolate which structural axis drives scaling.
Because both the frozen- and learned-trunk models train identical \texttt{wte} and \texttt{lm\_head} matrices under the same \texttt{Adam} schedule, the widening gain from $0.2642$ to $0.3843$ to $0.4397\text{ nats/token}$ across \texttt{Small-mid}, \texttt{Base}, and \texttt{Large} confirms that adding trainable \texttt{LUT-4} gates yields growing predictive value.
Across our four presets, however, block depth $L$, channel width $d$, and gate count $G = d$ scale together, leaving their individual contributions to be disentangled by decoupled ablations.

Second, it remains unclear why \texttt{FP32 Adam} overtakes \model between $3\text{M}$ and $10\text{M}$ tokens and maintains a steeper loss slope through $20\text{M}$ tokens (Figure~\ref{fig:baselines_cost}b).
We see two plausible hypotheses.
One is an \emph{optimization-rate limit}: committing sparse uniform $2\alpha/G$ single-gate flips without cross-step momentum may slow fine-grained refinement once $>95\%$ of unused gates have been recruited.
The other is a \emph{per-layer representation limit}: summing $G$ binary lookup tables over $63$-bin thresholded channels may restrict single-layer numerical resolution relative to continuous inner products.
Each hypothesis suggests a direct test: discrete momentum buffers or multi-stage residual bit-plane boosting would probe late-stage optimization, whereas pairing \texttt{LUT-4}-gated conditional bit shifts (generalizing the \texttt{AND-MUX} projection path) with a multiplier-free Walsh--Hadamard channel mix at a fixed gate budget would test expressivity.

Finally, system throughput and the remaining floating-point boundary layers pose practical challenges.
On GPUs optimized for dense matrix multiplications, bit-level gate evaluation still trails tensor-core throughput as the trunk grows, motivating specialized kernels or native FPGA/ASIC execution.
Meanwhile, while the Transformer trunk itself is purely Boolean, the token embedding and vocabulary projection remain in floating point; replacing these outer interfaces with discrete or factorized Boolean projections is a natural next step toward end-to-end Boolean language models.

\section{Conclusion}
\label{sec:conclusion}

We asked whether an autoregressive language model can learn by modifying the input wires and truth tables of Boolean logic gates directly, without storing latent floating-point gate weights in its Transformer trunk.
In \model, combining activation-side backward surrogates with chunked sequential gate updates trains multiplier-free \texttt{LUT-4} trunks of up to $155\text{M}$ gates from scratch, scaling consistently with token budget and circuit size while using over $70\%$ less peak memory than \texttt{Adam}.
Moreover, the growing advantage of learned circuits over frozen trunks at larger scales confirms that discrete rewiring and truth-table updates extract genuine predictive structure as capacity increases.
Taken together, these findings show that deep language models need not rely on continuous master weights to scale, pointing toward memory-efficient, logic-native architectures trained directly in the discrete domain.

\setlength{\bibsep}{2.5pt plus 0.5pt}

\end{document}